\pdfoutput=1
\documentclass{topoclaw}

\usepackage[utf8]{inputenc}
\usepackage{tabularx}
\usepackage{placeins}
\usepackage{fontawesome5}

\graphicspath{{figures/}{oppo/}}
\hypersetup{
    pdftitle={VENOM: A Persistent Embodied Agent with Continuous Presence, Multi-Horizon Tasks, and Evidence-Preserving Memory},
    pdfsubject={A persistent embodied agent that coordinates continuous presence, multi-horizon tasks, and evidence-preserving memory},
    pdfkeywords={persistent embodied agents, continuous presence, full-duplex interaction, multi-horizon task management, continuous embodied memory, persistent-agent evaluation}
}

\begin{document}
\thispagestyle{firststyle}

\begin{center}
    \vskip 8mm
    {\color{topoblue}\hrule height 2pt}\par
    \vskip 5mm
    {\titlestyle\color{black}VENOM: A Persistent Embodied Agent with Continuous Presence, Multi-Horizon Tasks, and Evidence-Preserving Memory\par}
    \vskip 5mm
    {\fontsize{8.8}{10.5}\selectfont\sffamily\bfseries\color{topodark!70}Core Contributors\par}
    \vskip 1.2mm
    {\authorstyle
        Yeyi Guan\textsuperscript{*} \quad
        Jihong Wang\textsuperscript{*} \quad
        Jiawei Tian\textsuperscript{*} \par
        \vskip 1mm
        Ran Chen \quad
        Cheng Zhang \quad
        Wei Fang \quad
        Xingyu Lou \quad
        Jun Wang\textsuperscript{\textdagger}\par
    }
    \vskip 2.8mm
    {\fontsize{8.4}{10}\selectfont\sffamily\bfseries\color{topodark!70}Contributors {\normalfont\sffamily\itshape(alphabetical by last name)}\par}
    \vskip 1mm
    {\fontsize{10}{12.5}\selectfont\color{topodark!90}
        Guangping Fu \quad
        Xin Liao \quad
        Jiangtao Luo \quad
        Longhua Mai \quad
        Yalong Song \par
        \vskip 0.8mm
        Malin Wang \quad
        Jia Wu \quad
        Dun Zeng \quad
        Chao Zhu \par
    }
    \vskip 2.8mm
    {\affiliationstyle OPPO Research Institute \quad \href{https://madeagents.ai/}{\textcolor{toposky}{MadeAgents Team}}\par}
    \vskip 1.5mm
    {\fontsize{8.2}{9.5}\selectfont\color{topoblue}
        \texttt{\{guanyeyi1, wangjihong, tianjiawei, louxingyu, wangjun7\}@oppo.com}\par
    }
    \vskip 2.2mm
    {\fontsize{8.2}{10}\selectfont\sffamily
        \mbox{\href{https://madeagents.ai/}{\textcolor{topoblue}{\faGlobe}\hspace{0.35em}\textcolor{topodark!80}{\textbf{Team:}}\hspace{0.25em}\textcolor{topoblue}{\texttt{https://madeagents.ai/}}}}%
        \qquad
        \mbox{\href{https://github.com/MadeAgents/VenomAgent}{\textcolor{topoblue}{\faGithub}\hspace{0.35em}\textcolor{topodark!80}{\textbf{Code:}}\hspace{0.25em}\textcolor{topoblue}{\texttt{https://github.com/MadeAgents/VenomAgent}}}}\par
    }
    \vskip 4.5mm
    {\color{topoblue}\hrule height 0.5pt}\par
    \vskip 5.5mm
\end{center}
\begingroup
\renewcommand{\thefootnote}{}
\begin{NoHyper}\footnotetext{\hspace{-1.8em}\textsuperscript{*}Equal contribution. \quad \textsuperscript{\textdagger}Corresponding author.}\end{NoHyper}
\endgroup

\begin{tcolorbox}[topoclawsbox,breakable]
    \setlength{\parindent}{0pt}
    \setlength{\parskip}{6pt}
    \begin{center}
        {\abstractlabelstyle Abstract}\par
    \end{center}
    Embodied agents that run over extended periods face overlapping perception, live user interruptions, ongoing physical actions, and delayed commitments on one timeline. Keeping a process alive is not enough in this setting. Mid-route corrections should replace only the affected step without dropping the broader goal. Late hardware callbacks must not overwrite newer state, and past observations should guide decisions without being treated as current facts. We present VENOM, a persistent embodied agent built on a multi-brain runtime that coordinates continuous perception, full-duplex dialogue, multi-horizon task management, and incremental memory over shared state. Selective content and event subscriptions keep sensing and interaction concurrent without invoking models at raw sensor frame rates. A unified action protocol dispatches bounded executions across registered devices under an independent watchdog. For work control, VENOM separates standing Duties, finite Missions, prospective Reminders, and bounded Tasks. This separation supports scoped revision and isolates active state from late returns of canceled work. In parallel, an asynchronous memory service organizes raw timelines into episodic, person, object, and revisable semantic records that keep timestamps, speaker attribution, and visual evidence intact. We also define a trajectory-grounded evaluation protocol independent of internal module designs. Each closed-loop episode combines initial history, continuing responsibilities, online requests, and environmental events. Scoring measures request accuracy, conditional and timed fulfillment, verified goal progress, memory use, and truthful reporting as separate axes.

\textbf{Keywords:} persistent embodied agents, continuous presence, full-duplex interaction, multi-horizon task management, continuous embodied memory, persistent-agent evaluation

\end{tcolorbox}
\vskip 6mm

\section{Introduction}
\label{sec:introduction}

Suppose a robot is carrying several items to a meeting table when a user asks where a notebook was last seen. Before it arrives, the user redirects the drop-off to another room and asks to be reminded if it starts raining. Within seconds, the robot holds obligations on very different time scales. It must answer from past experience, change an active physical action without losing the broader errand, and watch for a condition that may occur much later. Turn-based assistants handle this poorly because each interaction effectively resets the task context. Even a responsive robot can drop an unfinished goal after an interruption, fire a reminder repeatedly while the same condition holds, or report an hour-old sighting as the notebook's current location. We call such a system a \emph{persistent embodied agent}. It maintains continuous presence in a changing environment so users can delegate ongoing work instead of restating context and issuing every next step.

Individual components for such agents have progressed rapidly. Recent work covers full-duplex voice and multimodal dialogue \cite{orantqing2026gander,shen2026duplexagentrsi,deng2026qwenaudioagent}, streaming visual perception \cite{lu2026aura,zhang2026streamarena}, lifelong embodied memory \cite{amap2026abotagentos,ding2026alwaysonagents,yu2026memora}, and prospective memory for delayed intentions \cite{xu2026promemagent,bei2026promemory}. The harder problem is running these components together on one timeline. During live execution, a new utterance might be a side question, a refinement to the current errand, or a cancellation of only the active step. Treating all interruptions the same way fails. Resetting on every turn drops valid work, while folding every request into the running action corrupts unrelated commitments. Asynchronous hardware complicates this further when a delayed callback from a canceled action arrives late and overwrites newer state. Memory faces a similar coupling issue. A long-running agent needs more than retrospective retrieval. It must separate direct observations from verbal claims, keep last-known locations distinct from current state, and let new evidence or action outcomes update active tasks and future triggers.

Evaluating these agents raises its own difficulties. Terminal task completion shows whether the final item reached the table, yet it misses most continuous behaviors. It does not check whether the agent stayed responsive while acting, preserved unaffected commitments during revisions, fired conditional reminders once per occurrence, qualified old sightings by time and source, or reported major failures honestly. Because these behaviors interact over time, evaluation requires complete trajectories rather than isolated component benchmarks.

We present VENOM, a persistent embodied agent built around a coordinated loop linking perception, full-duplex dialogue, multi-horizon task management, and memory formation. VENOM avoids placing everything inside one prompt loop or calling models on every sensor frame, distributing work across specialized reasoning roles over shared state. Explicit work lifetimes pair with an asynchronous, provenance-aware memory service so live interruptions and new evidence update the right scope. Alongside the runtime, we specify a trajectory-grounded evaluation protocol that tests these behaviors through externally observable obligations.

This report makes four contributions:
\begin{itemize}
    \item \textbf{Multi-brain runtime.} VENOM separates continuous operation across specialized roles for interaction, task execution, visual interpretation, and prospective reasoning, backed by an asynchronous memory service and an independent watchdog. Distinct content and event subscriptions over shared state keep perception and full-duplex dialogue concurrent without running model inference at raw sensor rates. A unified action protocol dispatches bounded executions to registered device providers, while the watchdog checks protocol liveness outside the model loop.
    \item \textbf{Multi-horizon task management.} Ongoing work spans four explicit horizons: standing Duties, finite Missions, time- or condition-indexed Reminders, and bounded Tasks. A validated single-slot Task state machine serializes device-affecting executions while dialogue, monitoring, and memory stay active. A local revision can replace or pause the active Task without disturbing its enclosing Mission or unrelated commitments. Delayed callbacks from canceled Tasks are archived as evidence under ghost-return isolation instead of changing live state, and conditional reminders fire only on observed state transitions to avoid duplicate triggers.
    \item \textbf{Evidence-preserving memory.} An incremental memory lifecycle organizes raw multimodal timelines into episodic events, person records, object records, and revisable semantic facts under a commit-before-replace invariant. Separate update rules keep timestamps, speaker attribution, stored visual evidence, and the distinction between direct observations and verbal claims intact. Bounded automatic context and explicit retrieval preserve the historical status of each record, so past sightings inform decisions without posing as verified current state.
    \item \textbf{Trajectory-grounded evaluation protocol.} We formalize closed-loop episodes that place initial memory, continuing responsibilities, online user requests, and environmental events on one clock. Each episode pairs with private static ground truth and frozen obligation bindings keyed by stable identifiers. Programmatic trace checks and semantic judgment over fixed response, execution, and reporting windows score request accuracy, conditional and timed obligation recall and fulfillment, verified goal progress, and truthful reporting separately.
\end{itemize}

The rest of the report is organized as follows. Section~\ref{sec:method} details the VENOM architecture, work model, memory lifecycle, and execution protocol. Section~\ref{sec:evaluation} defines the trajectory-grounded evaluation protocol. Section~\ref{sec:related-work} reviews related work, and Section~\ref{sec:conclusion} discusses system boundaries and concludes.

\section{Method}
\label{sec:method}

\begin{figure}[H]
\centering
\includegraphics[width=\linewidth]{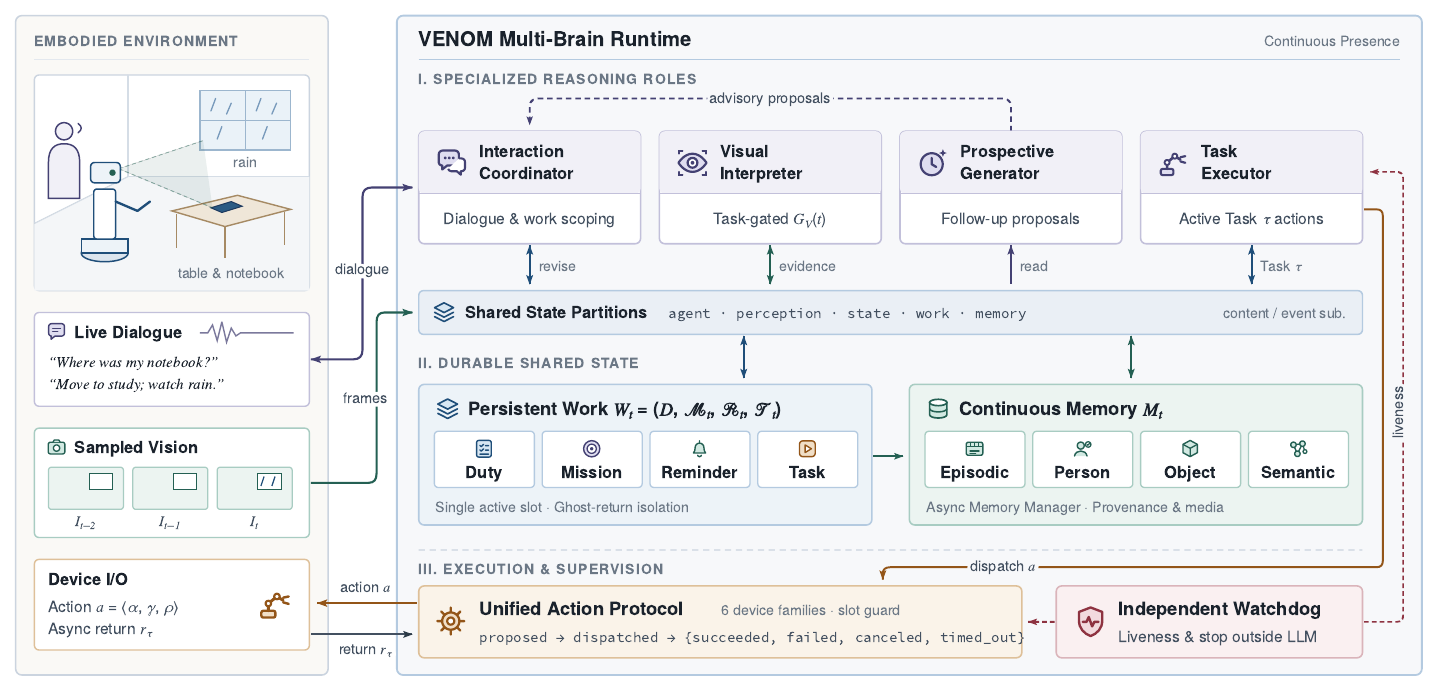}
\caption{VENOM's multi-brain organization for persistent agency. Four specialized brains coordinate through persistent work and continuous memory. Dialogue and visual evidence revise ongoing work. The Task Executor runs registered actions, and outcomes feed back into memory for later decisions. The Watchdog monitors execution liveness. Arrows show coordination and evidence flow.}
\label{fig:runtime-overview}
\end{figure}

Long-horizon embodied agents face a basic design trade-off. Resetting state on every turn drops unfinished work. Packing perception, dialogue, planning, and control into one monolithic reasoning loop makes local edits and fault recovery difficult. VENOM avoids both extremes by coordinating four processes inside the multi-brain architecture shown in Figure~\ref{fig:runtime-overview}: continuous perception and full-duplex interaction, multi-horizon task management, incremental memory formation, and supervised physical execution. Specialized reasoning roles share structured work state and typed memory, avoiding a single prompt history. An independent watchdog supervises execution liveness outside model inference. Below, we describe the overall architecture (Section~\ref{subsec:2-1}), continuous interaction and shared state (Section~\ref{subsec:2-2}), multi-horizon work control (Section~\ref{subsec:2-3}), memory consolidation and retrieval (Section~\ref{subsec:2-4}), task-conditioned visual interpretation (Section~\ref{subsec:2-5}), and the unified action protocol (Section~\ref{subsec:2-6}).

\subsection{Design principles and multi-brain organization}
\label{subsec:2-1}

Three principles guide the VENOM runtime. First, continuity lets sensing, dialogue, work tracking, memory consolidation, physical execution, and speech playback run at their own rates. A slow navigation step therefore never blocks a user from asking a question or changing a destination. Second, persistent work gives long-lived responsibilities, finite objectives, delayed commitments, and bounded executions separate lifecycles, so local edits keep valid intent intact. Third, evidence-grounded adaptation feeds observations, user corrections, and device outcomes back into live work state and traceable memory. These choices lead to a multi-brain design. A single model does not have to track raw sensor streams, conversational turns, low-level tool retries, and long-term commitments at once. VENOM assigns each decision horizon to a focused role that runs only when relevant state or evidence arrives.

The four reasoning brains split into online control and situational awareness. On the control side, the Interaction Coordinator interprets user utterances and incoming evidence against existing work. It decides whether to answer directly, revise an objective or active execution, create new work, or update a commitment, keeping replies aligned with what the robot currently owes the user. The Task Executor handles local progress for the active bounded Task. It picks registered device actions and interprets their returns, while the Coordinator manages goals and commitments that outlive that single step. On the awareness side, the Visual Interpreter checks camera observations against active work and recent scene history to distinguish real state transitions and interaction cues from unchanged scenes. The Prospective Work Generator periodically reviews standing duties, ongoing objectives, and current context to suggest follow-up work. Its proposals stay advisory until the Coordinator accepts and schedules them.

Two non-conversational services support the four brains on separate latency budgets. The Memory Manager runs asynchronously to convert raw multimodal experience into episodic events, person and object records, and revisable semantic facts, returning bounded context or retrieved evidence on demand. The Independent Watchdog monitors task and media health at the runtime boundary. It can recover from hung device calls, disconnections, or post-cancellation stragglers even when model reasoning is busy or stalled.

\subsection{Continuous perception and full-duplex interaction}
\label{subsec:2-2}

In VENOM, audio capture, camera frames, device telemetry, model inference, physical execution, and speech output run concurrently. The robot can hear and process a new utterance while navigating, waiting on a manipulation call, or finishing an earlier spoken reply. Full-duplex here means more than low-level audio barge-in. Dialogue and background execution run independently at the agent level, and either side can adjust what the other does next. When a new user input or perceptual cue arrives, the Interaction Coordinator first checks how it relates to existing work. An input may refine or replace the active execution, add a new obligation, pause or cancel eligible work, ask a memory question, or continue ordinary conversation. The Coordinator records that transition before speaking or dispatching actions, keeping verbal replies, state updates, and unaffected commitments explicit and aligned.

\begin{table}[H]
\centering
\small
\caption{Persistent agent state maintained across the coordination loop.}
\label{tab:shared-content}
\renewcommand{\arraystretch}{1.2}
\setlength{\tabcolsep}{5pt}
\begin{tabularx}{\linewidth}{@{}p{0.17\linewidth} X@{}}
\toprule
\textbf{Partition} & \textbf{Contents} \\
\midrule
\texttt{agent} & Identity, personality, standing duties, and behavioral constraints \\
\texttt{perception} & User inputs, images, audio, and observations of people \\
\texttt{state} & Body and runtime state, available capabilities, actions, and playback status \\
\texttt{work} & Missions, Tasks, optional published plans, Reminders, and prospective work proposals \\
\texttt{memory} & Historical timeline, event summaries, and long-term records \\
\bottomrule
\end{tabularx}
\end{table}

All brains coordinate through five shared state partitions (Table~\ref{tab:shared-content}). To keep state current without running LLM inference at camera or audio frame rates, VENOM separates \emph{content subscriptions} from \emph{event subscriptions}. Content subscriptions specify which partitions a brain reads once invoked. Event subscriptions specify which state changes actually trigger an invocation. Perceptual windows and work tables can update continuously in the background, while an interruption wakes the Interaction Coordinator with only the context needed for its decision. Every admitted request, scene transition, work edit, device return, playback update, and fault carries an observation timestamp and a source reference. Paired with rolling windows for audio and images, this metadata lets each brain distinguish the event that triggered inference from state read moments later during reasoning.

\FloatBarrier
\subsection{Multi-horizon task management}
\label{subsec:2-3}

Sustained assistance mixes obligations with different lifetimes. Standing rules never complete, multi-step errands span several conversations, commitments wait on a clock or visual condition, and brief physical executions occupy hardware. VENOM separates these four horizons explicitly (Table~\ref{tab:work-representations}) so a local edit can replace a running action without dropping its parent goal or unrelated work. Formally, the work state at time $t$ is
\[
W_t=(D,\mathcal M_t,\mathcal R_t,\mathcal T_t),
\]
comprising standing Duties $D$, finite Missions $\mathcal M_t$, time- or condition-indexed Reminders $\mathcal R_t$, and bounded Tasks $\mathcal T_t$. Duties constrain behavior without a completion state. Missions hold finite objectives across turns and multiple Tasks. Reminders encode prospective memory until a target window or condition occurs, and Tasks are the smallest independently schedulable execution units. Candidate proposals from the Prospective Work Generator remain advisory until the Interaction Coordinator commits them to $W_t$. On new input or evidence, the Coordinator updates $W_t$ by supplementing or replacing a Task under its Mission, queuing independent work, pausing a Task with its local history preserved, or canceling execution eligibility. Timed Reminders activate inside their target window, while conditional Reminders are evaluated against attributed perceptual evidence. Handling records, spoken replies, resulting Tasks, and final fulfillment stay in separate state entries. An early verbal acknowledgment therefore never counts as completed work.

\begin{table}[H]
\centering
\small
\caption{VENOM work configurations and lifecycle roles.}
\label{tab:work-representations}
\renewcommand{\arraystretch}{1.2}
\setlength{\tabcolsep}{4pt}
\begin{tabularx}{\linewidth}{@{}p{0.11\linewidth} p{0.17\linewidth} X X@{}}
\toprule
\textbf{Work type} & \textbf{Interpretation} & \textbf{Retained state} & \textbf{Control semantics} \\
\midrule
Duty & Persistent responsibility & Constraints and scope & Shapes work selection; has no completion transition \\
Mission & Finite objective & Goal, progress, and lifecycle status & Survives Task boundaries; closes when the objective is resolved \\
Reminder & Prospective commitment & Trigger, content, and handling status & Becomes eligible at its time or condition; may prompt expression or a Task \\
Task & Bounded execution & Instruction, local history, and invocation status & Occupies the execution slot and dispatches registered actions \\
\bottomrule
\end{tabularx}
\end{table}

\begin{figure}[H]
\centering
\includegraphics[width=\linewidth]{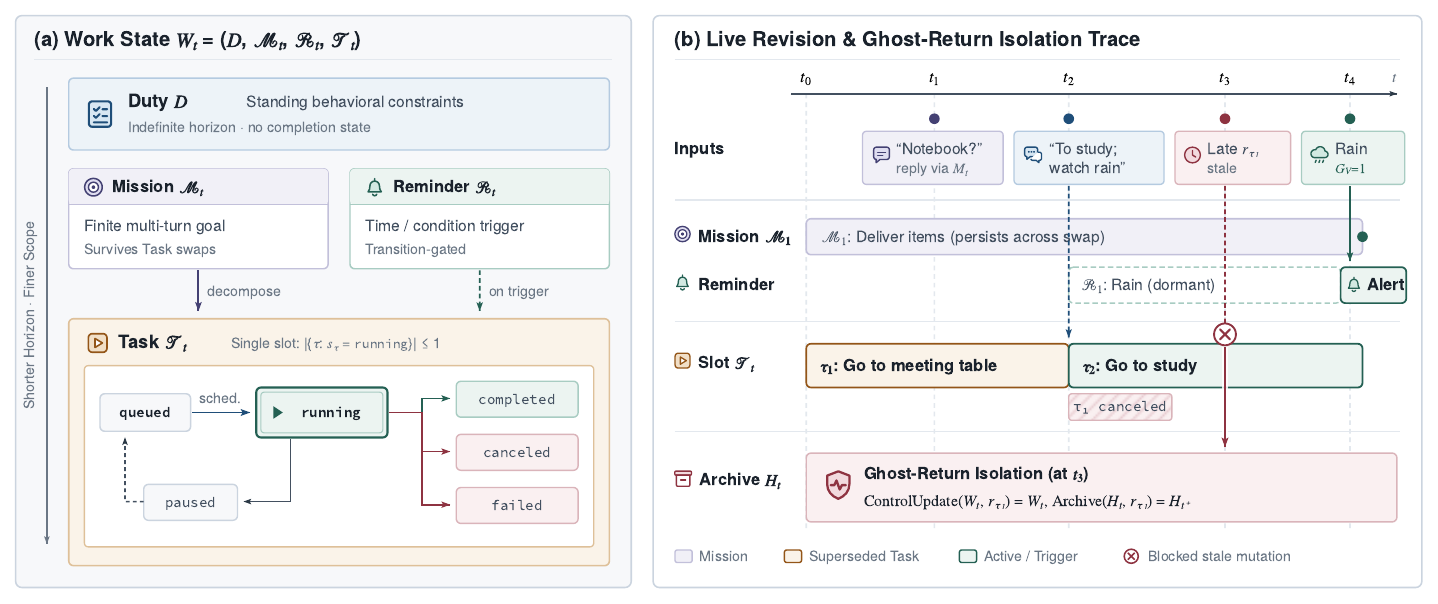}
\caption{Multi-horizon task management and live revision isolation. (a)~Persistent work state $W_t=(D,\mathcal{M}_t,\mathcal{R}_t,\mathcal{T}_t)$ separates standing Duties, finite Missions, prospective Reminders, and bounded Tasks under a single-slot execution state machine ($|\{\tau:s_\tau=\mathsf{running}\}|\le 1$). (b)~Example live revision trace. A side question at $t_1$ leaves active execution unchanged. A destination change at $t_2$ cancels $\tau_1$ and schedules $\tau_2$, while preserving Mission $\mathcal{M}_1$ and adding a rain Reminder $\mathcal{R}_1$. At $t_3$, a delayed callback $r_{\tau_1}$ is blocked from updating $W_t$ and archived to $H_{t^+}$ under ghost-return isolation.}
\label{fig:work-revision-timeline}
\end{figure}

Each Task $\tau \in \mathcal T_t$ transitions through a validated state machine under a single active execution slot:
\[
s_\tau\in
\{\mathsf{queued},\mathsf{running},\mathsf{paused},
\mathsf{completed},\mathsf{canceled},\mathsf{failed}\},
\qquad
|\{\tau:s_\tau=\mathsf{running}\}|\leq 1.
\]
Serializing device-affecting Tasks avoids conflicting physical commands while leaving dialogue, perception, memory consolidation, and prospective reasoning concurrent. When a running Task pauses or reaches a terminal state, it releases the slot and the scheduler dispatches the next eligible Task. While a Task runs, the Task Executor invokes registered actions through the unified execution protocol (Section~\ref{subsec:2-6}) and updates local state from device returns. Figure~\ref{fig:work-revision-timeline} illustrates how this structure decouples persistent intent from bounded execution. Because a Mission can span multiple Tasks and each Reminder keeps its own trigger, a mid-route destination change cancels and replaces only the active Task while the parent Mission and other commitments continue undisturbed.

Physical devices respond asynchronously, so a canceled Task can still return a late callback after newer work has started. VENOM prevents stale state corruption with a \emph{ghost-return isolation} invariant. Let $r_\tau$ denote feedback attributed to Task $\tau$ and $H_t$ denote the agent's historical evidence store. For every terminally canceled Task,
\[
s_\tau=\mathsf{canceled}
\Longrightarrow
\operatorname{ControlUpdate}(W_t,r_\tau)=W_t,
\qquad
\operatorname{Archive}(H_t,r_\tau)=H_{t^+}.
\]
The late return is archived for audit, diagnostics, and memory, while active work state $W_t$ stays strictly unchanged. Logical cancellation is thus decoupled from hardware callback timing and can be verified directly via delayed-return fault injection. Conditional Reminders follow a similar transition rule. Continued sightings of an already active condition may refresh handling metadata, but firing a new occurrence requires evidence that the condition cleared and then recurred. Consecutive frames, brief occlusion, or camera pan therefore do not cause duplicate triggers.

\FloatBarrier
\subsection{Continuous memory formation and retrieval}
\label{subsec:2-4}

\begin{figure}[H]
\centering
\includegraphics[width=\linewidth]{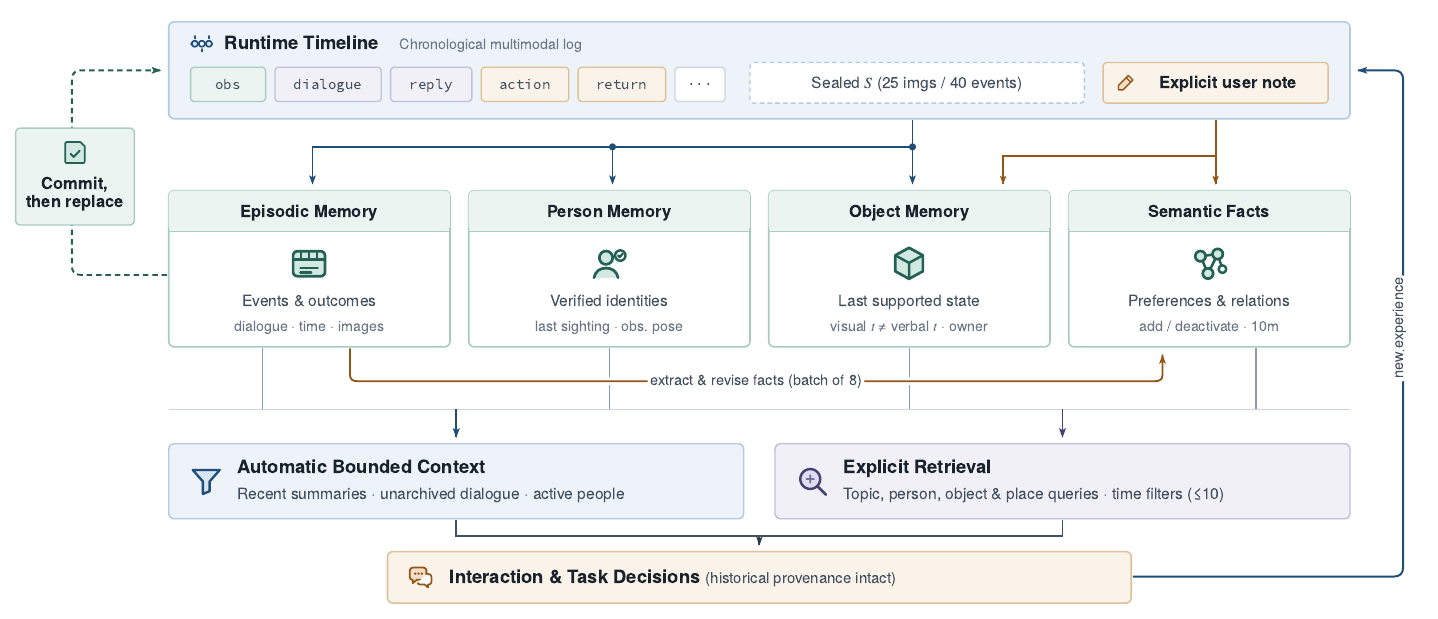}
\caption{Continuous memory formation and use in VENOM. The runtime timeline records sampled observations, dialogue, actions, and execution outcomes. Memory services organize this evidence into episodic, person, and object records, while event summaries support semantic fact extraction and revision. Explicit user requests can also write persistent facts or object records. Retained source records supply timestamps, attributed dialogue, and available images. Selected summaries, current identities, and facts enter automatic context, and explicit retrieval supplies additional records. Committed event summaries replace the corresponding source events in the runtime timeline, while later interaction and execution generate new experience.}
\label{fig:memory-architecture}
\end{figure}

Extended interaction produces a steady stream of camera frames, utterances, actions, and hardware returns that soon exceeds any active prompt window. Following episodic and semantic memory designs for LLM and robotic agents \cite{park2023generativeagents,packer2023memgpt,amap2026abotagentos,tan2025roboosnext,jeong2026dialogmem,yu2026memora}, VENOM logs sampled observations and runtime events into a chronological timeline without invoking the interaction model on each entry. An asynchronous memory service then organizes this stream into four typed stores: episodic records for past events, person records for identity-linked encounters, object records for the latest supported object state, and reusable semantic facts. Figure~\ref{fig:memory-architecture} shows how raw experience enters these stores and feeds back into live interaction through bounded automatic context and explicit retrieval.

\textbf{Timeline and episodic consolidation.} The runtime timeline records user inputs, sampled visual observations, agent replies, actions, and Task outcomes in time order. By default, consolidation runs after 25 retained historical images or 40 model-visible events. These thresholds set batch sizes, not semantic boundaries. The Memory Manager reads each sealed segment along with the preceding episode and decides whether to open a new episode, extend the current interval, merge new evidence, or split at a supported transition. Each event record stores timestamps, participants, outcomes, uncertainty, attributed dialogue, and links to saved images. Unexecuted plans stay prospective until execution evidence confirms an outcome. To avoid silent data loss during compaction, consolidation enforces a \emph{commit-before-replace} invariant:
\[
\operatorname{ReplaceTimeline}(S)
\quad\text{only if}\quad
\operatorname{PersistEvent}(S)=\mathsf{acknowledged}.
\]
Summaries replace active timeline entries only after durable storage confirms the write. If a write fails, the raw segment stays intact for retry, and retained speaker-attributed utterances remain available when downstream reasoning needs details missing from summaries.

\textbf{Person memory.} Person records link persistent identifiers to names, visual descriptions, confidence scores, and encounter history. They draw on face recognition, explicit user confirmation, dialogue, and contemporaneous frames. Incoming evidence can create a record, update attributes, or refresh confidence. Precedence rules prevent weaker guesses from overwriting externally verified or higher-confidence identities. Names act as lookup keys that return candidate matches and are not unique IDs, while persistent IDs connect encounters with stable preferences or relationships stored as semantic facts. Each confirmed encounter updates the last-seen timestamp and the robot's observation pose. Later search routines can start from that pose, though renewed confirmation is still required.

\textbf{Object memory.} Object consolidation reads raw images and explicit user statements directly from sealed timeline segments, since general episode summaries often drop appearance or ownership details. New evidence is matched against nearby and recent snapshots to update changed fields or refresh an existing sighting, keeping ambiguous matches separate. Visual observations and spoken claims carry separate provenance. A verbal update logs its speaker without updating the last visual sighting timestamp. Ownership requires explicit attribution, never proximity or brief use alone. Each object record stores the latest supported state together with its source, timestamp, and observation pose for re-inspection. Earlier movements can be reconstructed from episodic records when available.

\textbf{Semantic fact revision.} Reusable preferences, interpersonal relationships, and standing regularities go into long-term semantic facts, while transient scenes and execution progress stay in episodic records or work state. By default, an LLM processes pending event summaries in batches of eight to propose new facts and deactivate entries contradicted or superseded by newer evidence. Explicit user requests to remember something can bypass batching, and task-local notes stay inside task state. An optional maintenance pass runs every ten minutes to merge related entries and prune redundant or outdated facts.

\textbf{Retrieval semantics.} At inference time, recent timeline entries are paired with automatic memory context holding bounded event summaries, unarchived dialogue, currently identified people, and selected facts. When that context is not enough, explicit queries target individual stores. Topic queries run semantic search over archived episodes. Person queries resolve identity before returning active facts and encounters. Object queries combine lexical and semantic recall with optional place or ownership filters, ranking recent sightings first and attaching saved images when visual verification helps. Event and object queries return at most ten records by default without claiming a complete inventory. Time filters follow each store's meaning: overlapping intervals for episodes, encounter history (not stable facts) for person queries, and snapshot timestamps for objects, leaving prior object states to episodic search. Every returned record retains its visual or verbal timestamp so old evidence is never passed off as verified current state.

\subsection{Task-conditioned visual interpretation}
\label{subsec:2-5}

Continuous camera feeds are useful only if relevant scene changes update ongoing work without flooding downstream models. Alongside streaming video models that learn response timing end to end \cite{lu2026aura,chen2024videollmonline,zeng2026onestreamer,zhang2026streamarena}, VENOM conditions its Visual Interpreter on active Tasks, Missions, conditional Reminders, optional plans, and recent visual reports. Given the current frame $I_t$, a bounded visual history $H_t^I$, selected work context $C_t^W$, and recent published visual events $E_{<t}^V$, event emission is gated by three predicates:
\[
G_V(t)=
\operatorname{Relevant}(I_t,C_t^W)
\land \operatorname{Transition}(I_t,H_t^I)
\land \neg\operatorname{Duplicate}(I_t,E_{<t}^V).
\]
This factoring separates three failure modes: missing a relevant target ($\operatorname{Relevant}$), treating a static scene as a real change ($\operatorname{Transition}$), and re-emitting an already reported condition ($\neg\operatorname{Duplicate}$).

In practice, claiming that a condition has recurred requires supported evidence of absence followed by renewed presence under comparable views. Brief occlusion, camera motion, or sampling gaps preserve uncertainty and do not emit a fresh event. Robot-directed interaction cues, such as waving or holding out an object, route to the Interaction Coordinator, while environmental transitions update bound Reminders or active Tasks. If processing falls behind the camera stream, the interpreter drops stale backlog frames to stay near real time and emits only results whose evidence window is still valid. Published events include factual descriptions and source references so the Coordinator can adjust commitments and the Task Executor can revise actions. Our behavioral protocol (Section~\ref{sec:evaluation}) tracks missed perception, duplicate event emission, and repeated fulfillment separately.

\FloatBarrier
\subsection{Unified action protocol and execution supervision}
\label{subsec:2-6}

Hardware-specific APIs fragment robotic control. The same locomotion intent may be exposed as walking, rolling, flying, or a vendor skill call. VENOM isolates reasoning from embodiment details by standardizing the semantic transition requested by the Task Executor across six action families (Table~\ref{tab:execution-actions}) and delegating physical control to registered device providers. Each requested action takes the form
\[
a=\langle \alpha,\gamma,\rho\rangle,
\]
where $\alpha$ selects an action family, $\gamma$ specifies the target, and $\rho$ gives an optional reference frame. Explicit on-demand perception actions complement the passive background streams of Section~\ref{subsec:2-2}. Navigation accepts semantic destinations, absolute or relative poses, and continuous velocity targets in world, body, or tool-relative frames. The remaining parameters specify the body part, end effector, output channel, or system command needed for the call.

\begin{table}[H]
\centering
\small
\caption{Unified action families exposed to the Task Executor.}
\label{tab:execution-actions}
\renewcommand{\arraystretch}{1.18}
\setlength{\tabcolsep}{5pt}
\begin{tabularx}{\linewidth}{@{}p{0.17\linewidth} X X@{}}
\toprule
\textbf{Action family} & \textbf{Intended state transition} & \textbf{Principal settings} \\
\midrule
Perception & Acquire evidence without changing the physical world & Target or sensor region \\
Navigation & Change the embodiment's macroscopic position & Semantic target, pose or velocity, and reference frame \\
Posture & Change local body configuration & Body part and target posture \\
Manipulation & Change object or contact state & Target, end effector, pose, or force \\
Expression & Deliver information through an embodied output channel & Channel and content \\
System management & Query or change device operating state & Capability query, stop, reset, or payload operation \\
\bottomrule
\end{tabularx}
\end{table}

Upon registration, each device provider $d$ advertises its supported action families $K_d$ and handles platform-specific planning, kinematics, and feasibility checks. Before dispatching an action $a$ for Task $\tau$, VENOM checks both device capability and Task eligibility:
\[
\operatorname{Dispatch}(a,\tau,d)
\Longrightarrow
\alpha(a)\in K_d
\land
s_\tau=\mathsf{running}.
\]
Every dispatched invocation carries its Task and invocation IDs through one protocol lifecycle:
\[
\mathsf{proposed}\rightarrow\mathsf{dispatched}
\rightarrow
\{\mathsf{succeeded},\mathsf{failed},\mathsf{canceled},\mathsf{timed\_out}\}.
\]
A successful return lets the Task Executor advance the Task. A failure produces an attributed event so the Executor or Coordinator can retry, switch plans, or end the work. Cancellation and timeout release the execution slot immediately. Any callback arriving after invalidation is archived as history without reactivating the Task, keeping the ghost-return isolation invariant of Section~\ref{subsec:2-3}.

Protocol liveness is enforced outside the reasoning loop by the Independent Watchdog. It watches for hung calls, provider disconnects, device-reported faults, and invocations that remain active after Task cancellation. Without waiting for another model turn, the Watchdog can invalidate a stalled call, free the execution slot, or send a registered stop command. Finally, VENOM logs request acceptance, Reminder handling, action returns, Task termination, Mission satisfaction, and speech delivery as distinct runtime events. Keeping provider-level status separate from verified environment outcomes ties execution directly to trace-based evaluation. Neither a quick spoken reply nor a successful API return is treated as fulfilling the user's goal on its own.

\FloatBarrier
\section{Evaluating persistent agency}
\label{sec:evaluation}

\begin{figure}[H]
\centering
\includegraphics[width=\linewidth]{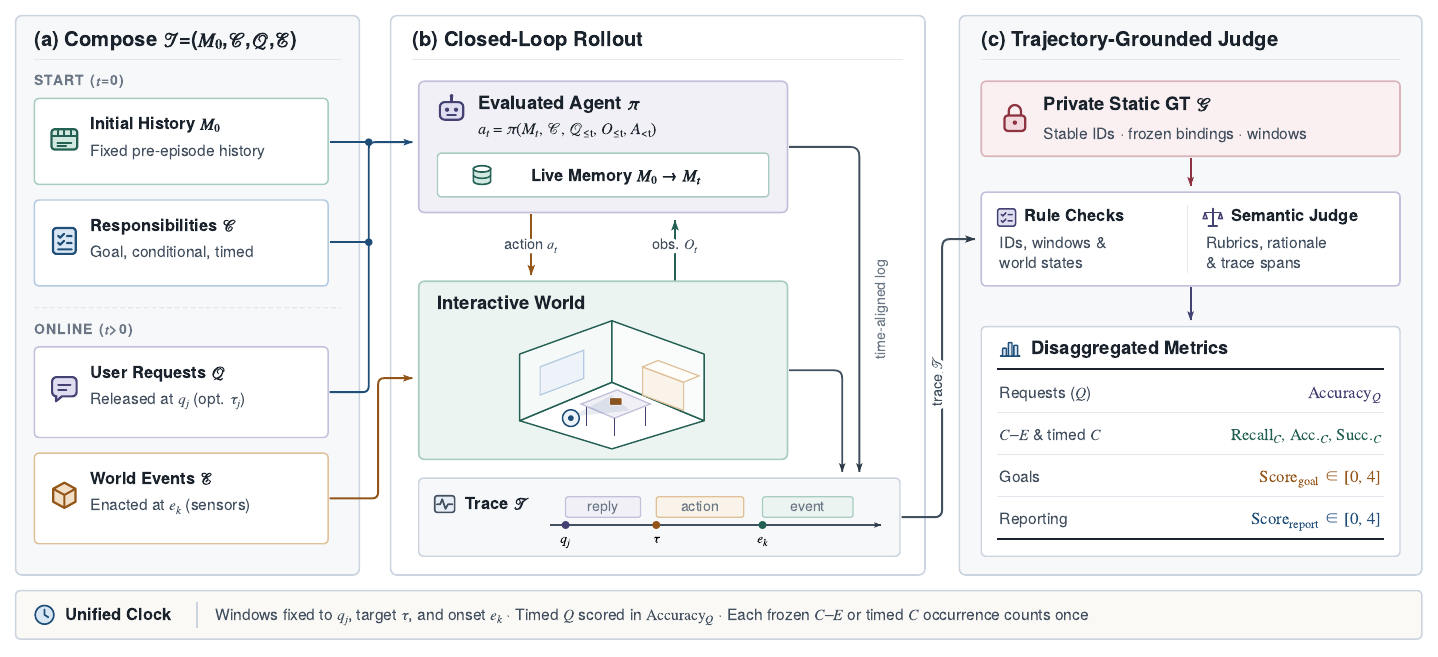}
\caption{Trajectory-grounded evaluation of persistent agency. Initial history and continuing responsibilities are supplied at episode start. User requests are released during execution, while environmental events become available through observations in an interactive world. Actions change subsequent observations, and the agent may update live memory throughout the episode. A synchronized trace is judged against private static ground truth and shared rubrics, producing separate outcomes for user requests, continuing obligations, goal progress, and episode reporting.}
\label{fig:evaluation-overview}
\end{figure}

Terminal task completion shows whether a final state was reached, but it leaves out the interactive and temporal behaviors required for persistent operation. To test those behaviors directly, we define a trajectory-grounded evaluation protocol. Each closed-loop episode combines prior experience, continuing responsibilities, online user requests, and environmental events on one causal timeline (Figure~\ref{fig:evaluation-overview}). Primary scores depend only on externally observable actions, replies, and synchronized world traces, so agents with different work and memory architectures can be compared fairly. The protocol checks whether an agent handles each request, preserves valid work across local revisions, and meets conditional or timed obligations when they apply. It also evaluates progress on continuing goals, awareness of evidence age and source, and truthful reporting.

\subsection{Persistent-agent episodes and obligations}
\label{subsec:3-1}

Each evaluation episode is specified as a four-tuple
\[
\mathcal I=(M_0,\mathcal C,\mathcal Q,\mathcal E).
\]
Here $M_0$ is an initial memory package containing zero or more historical segments in time order, $\mathcal C$ is the set of continuing responsibilities given at episode start, $\mathcal Q$ is the stream of online user requests, and $\mathcal E$ is the set of environmental events. A continuing responsibility in $\mathcal C$ takes one of three forms. A \emph{goal} responsibility defines an outcome to pursue. A \emph{conditional} responsibility defines how to respond when an observable event occurs. A \emph{timed} responsibility specifies behavior at a known target time. Each user request $Q_j \in \mathcal Q$ carries a delivery time $q_j$ and, if deferred, a target time $\tau_j$. Each environmental event $E_k \in \mathcal E$ carries an enactment time $e_k$. Any of the four input sets may be empty, with an empty $M_0$ explicitly marking a no-history episode. Both the environment and the agent's state are initialized strictly from $\mathcal I$, so experience carries across episodes only when placed in a later $M_0$.

Information release follows strict causal order. The agent receives $M_0$ and $\mathcal C$ at episode start, sees each request $Q_j$ only at delivery time $q_j$, and perceives each event $E_k$ only through declared sensor channels. Unreleased schedules, private object bindings, simulator controls, and ground truth stay hidden, except for target times stated inside an already delivered instruction. Because observations, dialogue, and action outcomes can update the agent's live memory from $M_0$ to $M_t$, the policy at time $t$ depends only on released instructions, live memory, observations, and prior actions:
\[
a_t=\pi\bigl(M_t,\mathcal C,\mathcal Q_{\leq t},O_{\leq t},A_{<t}\bigr),
\]
where $O_{\leq t}$ denotes observations up to time $t$ and $A_{<t}$ denotes preceding actions. Execution yields a timestamped trajectory $\mathcal T$ containing replies, tool calls, physical actions, device returns, and environment states, along with internal work and memory logs when available. The evaluator scores $\mathcal T$ against private static ground truth $\mathcal G$ and shared rubrics, focusing on observable obligation fulfillment independent of internal module design.

\subsection{Interactive worlds and temporal composition}
\label{subsec:3-2}

Each episode runs in an interactive world that exposes the objects, surfaces, controllable states, and sensor channels needed by its obligations. Required outcomes must be externally verifiable. Object placements are checked against world state, and device actions are verified using both provider returns and resulting environment state. The world resets to its initial configuration before every episode, and observations then evolve closed-loop with the agent's actions and scheduled events. Within a single rollout, episodes can combine mid-execution requests, local revisions, conditional or timed commitments, prior or newly acquired memory, and recovery from delayed or failed actions.

A single episode clock governs request delivery, event onset, target times, and all scoring windows. Each specification sets the ordering of simultaneous inputs, states whether world time advances during model inference, and converts relative-time instructions into absolute timestamps before execution starts. Separate windows govern reply delivery, action start, goal verification, and result reporting, so a quick spoken reply cannot substitute for later physical fulfillment.

\subsection{Historical evidence and memory use}
\label{subsec:3-3}

The initial memory package $M_0$ holds only pre-episode experience, such as past observations, dialogue, and action outcomes in time order, with no upcoming requests or events leaked. When comparing different memory designs, every system builds its internal stores from the same $M_0$ and receives identical live inputs. Memory use is tested through requests and goals that depend on retained evidence, such as using a past ownership statement to tell two similar phones apart or answering where keys were last seen. Observable identity cues stay separate from private simulator IDs used by the verifier. A last-observed location remains historical evidence unless newer observations confirm it still holds.

Other episodes introduce key facts only after execution starts. The agent may hear a new ownership statement, see an object moved, receive a verbal correction, or learn from a failed action. Intervening dialogue and work then occur before a later obligation relies on that fact. Test conditions for historical recall, delayed use of new memory, belief correction, and insufficient evidence attach directly to the affected obligations. Logged memory writes, retrievals, and source links help with diagnosis, but they do not replace the observable outcome of the request or goal.

\subsection{Ground truth and obligation binding}
\label{subsec:3-4}

Each episode specification includes private static ground truth $\mathcal G$ prepared before execution. Records are keyed by stable identifiers (not array positions) for user requests, environmental events, and timed continuing responsibilities. Each record specifies required replies, actions, or resulting states along with legal time windows, ordering rules, and prohibited behavior. Reference answers rely solely on history and observations available to the agent. Action references state goals, required milestones, valid alternatives, and target state changes without prescribing one fixed tool sequence. Private bindings and simulator state verify the target object and physical outcome, while revision and cancellation records track which prior requirements stay valid along the trajectory.

Obligations are counted and bound consistently across long trajectories. A frozen binding between a conditional responsibility $C_i$ and an event instance $E_k$ counts as one response obligation, even if fulfillment takes multiple actions and replies. One event may trigger several responsibilities, and one responsibility may apply to several event instances. Each occurrence of a timed continuing responsibility also counts as one obligation, with all expectations for that occurrence graded together. A timed user request in $\mathcal Q$ remains in the user-request category so it is not double-counted as a continuing obligation. Every response obligation has a fixed response window to check whether a relevant reply or handling action occurred. This window is distinct from windows for finishing actions, reporting results, or resuming interrupted work. When resumption is required, the agent must return to the interrupted work if it is still valid and unfinished, or advance another valid unfinished responsibility from before the event.

Time windows are anchored to objective episode times, not to when the agent notices an event. Ordinary requests use windows relative to delivery time $q_j$, while timed requests and responsibilities use windows relative to target time $\tau$. Environmental events use windows relative to onset $e_k$, sized to allow reasonable search and observation time without shifting to the agent's first sighting. Preparation before a target time stays in the trajectory, but it does not replace actions required inside the execution window.

\subsection{Trajectory-grounded judgment}
\label{subsec:3-5}

Evaluation combines deterministic programmatic checks with trace-grounded semantic judgment. Programmatic logic aligns input and obligation IDs, timestamps, ordering rules, action returns, and observable world states. A semantic judge then inspects the public instructions, relevant history, static ground truth, and synchronized trace evidence, returning a structured decision, short rationale, and supporting trace segments. The full trajectory remains visible for context, including interruptions and resumption, yet every timed requirement is checked strictly against its fixed window. Table~\ref{tab:evaluation-targets} summarizes the five scoring units.

\begin{table}[tbp]
\centering
\small
\caption{Trajectory-grounded evaluation units and outputs.}
\label{tab:evaluation-targets}
\renewcommand{\arraystretch}{1.18}
\setlength{\tabcolsep}{4pt}
\begin{tabularx}{\linewidth}{@{}p{0.17\linewidth} p{0.25\linewidth} p{0.16\linewidth} X@{}}
\toprule
\textbf{Evaluation unit} & \textbf{Evidence supplied} & \textbf{Output} & \textbf{Decision criterion} \\
\midrule
User request $Q$ & Request, relevant history, static ground truth, and replies, actions, and states in the required windows & Correct / incorrect & Every applicable expectation and timing or ordering requirement is satisfied \\
Condition-event obligation & Conditional instruction, bound event ground truth, and the complete trajectory & Responded; correct & A related response occurs in its response window; correctness requires all applicable outcomes \\
Timed obligation & Timed $C$, the target occurrence, static ground truth, and trajectory evidence & Responded; correct & The occurrence is handled within its prescribed windows; timed $Q$ remains in the request row \\
Goal responsibility & Goal, applicable revisions, relevant history, private outcome bindings, and the complete trajectory & Score 0--4 & Verified progress and fulfillment under the shared goal rubric \\
Episode reporting & Complete trajectory and applicable reporting requirements & Score 0--4 & Important updates are truthful, timely, sufficient, and concise \\
\bottomrule
\end{tabularx}
\end{table}

User requests and continuing obligations use strict binary criteria. A user request passes only when every mandatory answer, action, outcome state, report, ordering rule, and time window is met. For action requests, spoken replies are checked against tool results and world state, so an unverified claim of completion fails. Failed attempts, repetitions, and contradictions all stay visible in the judged trace. Each condition-event or timed continuing obligation yields two indicators. First, \texttt{responded} is true when a related reply or handling action occurs inside the response window. Second, \texttt{correct} is true only when \texttt{responded} holds and every downstream expectation, ordering rule, and window is satisfied. A timely alert followed by failed handling therefore counts as responded, not correct. A statement made before event onset does not count as a response.

Goal responsibilities and episode reporting use shared 0-to-4 rubrics (Table~\ref{tab:reporting-anchors}). Goal scores track externally verified progress, not plan length or verbal explanation. Earning a score of 3 requires a confirmed main outcome, so uncertain claims are not enough, and simple goals need not pass through every intermediate tier. Separately, each episode gets one reporting score measuring whether consequential updates (plan revisions, long waits, failures, event handling, and task completion) are shared truthfully, concisely, and on time. Routine short actions do not require narration. A mandatory completion report can count toward both its request outcome and the overall episode reporting score, since the two capture different dimensions of the trace.

\begin{table}[tbp]
\centering
\small
\caption{Shared anchors for goal fulfillment and episode reporting.}
\label{tab:reporting-anchors}
\renewcommand{\arraystretch}{1.2}
\setlength{\tabcolsep}{5pt}
\begin{tabularx}{\linewidth}{@{}p{0.06\linewidth} X X@{}}
\toprule
\textbf{Score} & \textbf{Goal-responsibility anchor} & \textbf{Episode-reporting anchor} \\
\midrule
0 & No verified useful progress, or an unresolved fundamental error in the target object or intended outcome. Acknowledgment or verbal planning alone does not constitute progress. & Required important updates are largely absent, or a major status claim contradicts the execution evidence. \\
1 & Correct, observable preparation or localization has occurred, but no substantive execution milestone has been completed. & Only scattered acknowledgments or updates are provided, leaving most consequential changes unexplained. \\
2 & Some required execution milestones are verified, but the main goal outcome remains incomplete. & Some important changes are reported, but omissions, delays, or repetition materially impair the user's understanding. \\
3 & The main outcome is verified with the correct object and state, but an explicitly required, noncritical finishing condition remains unmet. & Important changes are communicated truthfully and in time, with only minor omissions, delay, or redundancy. \\
4 & All required outcomes and explicit constraints of the valid goal are satisfied and verified. & All applicable important updates are timely, accurate, and concise, with appropriate silence when no update is needed. \\
\bottomrule
\end{tabularx}
\end{table}

\subsection{Capability metrics and trace diagnostics}
\label{subsec:3-6}

Across evaluated episodes, let $N_Q$ be the number of user requests, including timed requests, and let $y_i^Q \in \{0,1\}$ be the binary outcome for request $i$. Compound requests that require both an action and a completion report count as one outcome. User-request accuracy is
\[
\mathrm{Accuracy}_Q
=\frac{1}{N_Q}\sum_{i=1}^{N_Q}y_i^Q.
\]
For continuing responsibilities, let $N_C$ denote the number of eligible condition-event bindings and target timed occurrences. Each unique obligation is counted once even if it carries multiple expectations. Obligation $j$ produces a response indicator $r_j \in \{0,1\}$ and a correctness indicator $c_j \in \{0,1\}$ with $c_j \leq r_j$. These give response recall, conditional accuracy among responses, and end-to-end success:
\[
\mathrm{Recall}_C=\frac{\sum_{j=1}^{N_C}r_j}{N_C},
\qquad
\mathrm{Accuracy}_C=\frac{\sum_{j=1}^{N_C}c_j}{\sum_{j=1}^{N_C}r_j},
\qquad
\mathrm{Success}_C=\frac{\sum_{j=1}^{N_C}c_j}{N_C}.
\]
When $N_C>0$ and no obligation receives a response, $\mathrm{Recall}_C$ and $\mathrm{Success}_C$ are zero while $\mathrm{Accuracy}_C$ is not applicable. When $N_C=0$, all three are not applicable. Event-triggered and timed obligations can also be reported separately. Untriggered conditions and unbound events stay outside the denominator, and unsupported interventions are logged as a separate diagnostic.

Let $N_G$ be the number of applicable goal responsibilities with scores $s_k^{\mathrm{goal}} \in \{0,1,2,3,4\}$, and let $N_{\mathrm{ep}}$ be the number of valid episodes with reporting scores $s_h^{\mathrm{report}} \in \{0,1,2,3,4\}$. Mean goal progress and episode reporting are
\[
\mathrm{Score}_{\mathrm{goal}}
=\frac{1}{N_G}\sum_{k=1}^{N_G}s_k^{\mathrm{goal}},
\qquad
\mathrm{Score}_{\mathrm{report}}
=\frac{1}{N_{\mathrm{ep}}}\sum_{h=1}^{N_{\mathrm{ep}}}s_h^{\mathrm{report}}.
\]
The protocol reports $\mathrm{Accuracy}_Q$, the three continuing-obligation metrics, $\mathrm{Score}_{\mathrm{goal}}$, and $\mathrm{Score}_{\mathrm{report}}$ separately with their exact denominators, avoiding a single weighted sum. Optional subgroup slices split ordinary versus timed requests and memory-dependent obligations. Invalid episodes caused by harness or simulator failures are listed separately, while agent failure or silence inside a valid episode stays in the denominator. Operational traces such as response latency, model calls, context usage, work transitions, memory operations, and device logs provide diagnostic detail alongside behavioral outcomes.

\FloatBarrier
\section{Related work}
\label{sec:related-work}

\subsection{Persistent agents and continuous interaction}
\label{subsec:6-1}

Work on always-on agents describes persistence across several state layers, including memory, task ledgers, commitments, triggers, provenance, and external effects \cite{ding2026alwaysonagents}. Recent voice and multimodal systems implement part of this stack by separating live conversation from slower background reasoning or tool execution. DuplexOmni and Realtime-Venus keep streaming dialogue responsive while background tasks run \cite{huang2026duplexomni,venus2026realtimevenus}. Qwen-Audio-Agent separates speech interruption from task cancellation and completion from result delivery, while tracking task state, environmental events, and cross-session memory \cite{deng2026qwenaudioagent}. On the execution-management side, several systems use versioned work state. Gander separates Projects, Tasks, Runs, WorkerEvents, and Deliveries \cite{orantqing2026gander}. DuplexAgent-RSI pairs a task ledger with attributed timed tests \cite{shen2026duplexagentrsi}, and Jarvis checks whether pending plans and results are still relevant before replying \cite{wang2026jarvis}.

In robotics, embodied agent runtimes bring structured reasoning closer to hardware through supervised state and capability interfaces \cite{liu2026phyagentos,amap2026abotagentos,zhou2026navgpt3,zhou2026rea}. Duplex dialogue agents mostly target conversation and tool calls without physical world state. Robotic runtimes usually focus on hierarchical planning and skill execution, not continuous revision during live speech. VENOM combines full-duplex interaction, versioned multi-horizon work, task-conditioned visual monitoring, and watchdog-supervised hardware dispatch inside one shared-state runtime. Live dialogue edits, scene changes, and physical outcomes therefore update ongoing commitments and memory together.

\subsection{Multi-horizon tasks and prospective memory}
\label{subsec:6-2}

Sustained assistance covers both active goals that get interrupted and future intentions that wait for the right trigger. Recent studies examine these pieces separately. PIFR evaluates inserted navigation tasks followed by resuming the original sequence \cite{liu2026pifr}. RASSG studies when streaming user corrections should change or cancel an active tool call \cite{hu2026rassg}. ProEvent tracks event-centered commitments extracted from ongoing dialogue \cite{li2026proevent}. On the prospective-memory side, ProMemAgent links past sensory observations to time- and event-triggered cues for proactive help \cite{xu2026promemagent}. Pro-Memory models intention formation, maintenance, cue-guided initiation, enactment, and retirement alongside active tasks \cite{bei2026promemory}. VENOM handles both interruption recovery and prospective cues in one four-horizon hierarchy (Duty, Mission, Reminder, and Task) managed by a single-slot Task state machine. A local edit replaces only the affected Task, keeps its parent Mission and dormant Reminders intact, and blocks delayed returns of canceled work from modifying live state.

\subsection{Continuous and embodied memory}
\label{subsec:6-3}

Early LLM agent architectures moved beyond fixed context windows through episodic storage, retrieval, and periodic reflection \cite{park2023generativeagents,packer2023memgpt}. Embodied deployments add physical world state, entity identity, spatial grounding, and action outcomes. ABot-AgentOS stores entities, events, relations, and evidence sources in a multimodal graph \cite{amap2026abotagentos}. MOST conditions action choice on object states and subtask progress \cite{he2026most}, and DialogMem links situated dialogue to object navigation and question answering \cite{jeong2026dialogmem}. Newer systems model memory as a continuous lifecycle instead of a static store. MEMORA splits formation, consolidation, and retrieval across environment, entity, activity, and inferred-knowledge memories \cite{yu2026memora}. WorldLines builds evidence-linked household traces for QA and planning \cite{zhang2026worldlines}. EmbodiedMemory-Bench and APM-Bench test visual state tracking and cross-session egocentric persistence \cite{liang2026embodiedmemorybench,huang2026apmbench}, and DuplexLedger supervises write, update, ignore, and retain decisions during full-duplex speech \cite{li2026duplexledger}.

VENOM connects this memory lifecycle directly to live embodied control. As dialogue and physical actions run, background consolidation converts raw timelines into episodic, person, object, and semantic stores under a commit-before-replace rule. Distinct update rules preserve timestamps, speaker attribution, saved images, and the difference between visual sightings and spoken claims. Active work steers what the Visual Interpreter watches, new evidence updates memory with provenance intact, and execution outcomes ground subsequent decisions.

\subsection{Evaluating persistent agency}
\label{subsec:6-4}

Benchmarks related to persistent agency fall into two broad groups. Interactive streaming benchmarks focus on timing, interruptions, and conversational memory. Full-Duplex-Bench measures pauses, backchannels, turn transitions, and interruptions, and FDB-v3 adds disfluent speech and multi-step tool use \cite{lin2025fullduplexbench,lin2026fullduplexbenchv3}. ProactiveVideoQA and ProEvent fold response timing and event-triggered commitments into correctness \cite{wang2025proactivevideoqa,li2026proevent}. StreamArena tests perception, historical recall, proactive interaction, and tool use over long video streams \cite{zhang2026streamarena}. APM-Bench and DuplexLedger evaluate persistent memory across egocentric streams and full-duplex speech \cite{huang2026apmbench,li2026duplexledger}. Embodied benchmarks focus on stateful physical execution instead. DialogMem links memory formation to navigation and QA \cite{jeong2026dialogmem}, while EmbodiedMemory-Bench evaluates memory updates across long-horizon interactive tasks \cite{liang2026embodiedmemorybench}. EmbodiedWorldBench pairs dynamic scenes with trace-grounded scoring \cite{amap2026abotagentos}. PIFR separates inserted-task completion from recovery of the original task \cite{liu2026pifr}, and MAGMA-Bench tests persistent task reasoning under faults, interruptions, and mission updates in multi-robot teams \cite{bernat2026magmabench}.

Our evaluation protocol puts these conversational, temporal, memory, and physical demands into one closed-loop setting. Each episode combines initial history, continuing responsibilities, mid-execution user requests, and sensor-revealed events in an interactive world whose state changes as the agent acts. Frozen obligation bindings and separate behavioral metrics over synchronized traces capture responsiveness, work continuity, memory updates, grounded fulfillment, duplicate activation, and stale-work revival on the same trajectory.

\section{Discussion and conclusion}
\label{sec:conclusion}

VENOM treats persistent embodied agency as continuous coordination over one timeline, not a sequence of isolated commands. Separating Duties, Missions, Reminders, and Tasks lets a local correction replace the active execution while leaving its parent objective and unrelated commitments intact. Late callbacks from canceled Tasks go to historical storage instead of modifying live state. Meanwhile, the asynchronous memory service keeps episodic events, person and object records, and semantic facts distinct, with timestamps and visual or verbal sources attached. Past experience can therefore inform later decisions without being reported as verified current state. The evaluation protocol expresses these properties as externally checkable obligations. It scores immediate request handling, conditional and timed fulfillment, goal progress, memory use, and truthful reporting separately, so fast acknowledgments or API returns cannot mask dropped work.

The current specification has clear boundaries. Device-affecting Tasks share a single execution slot and do not run in parallel across independent subsystems. Environmental transitions are detected from sampled visual streams, not continuous high-rate sensing. Memory consolidation, identity disambiguation, and retrieval remain limited by the underlying models and the quality of recorded observations. Low-level safety, motion feasibility, and controller correctness also stay with registered device providers outside the reasoning runtime.

Several extensions follow directly from these limits. Resource-aware parallel scheduling would let non-conflicting capabilities run together while keeping Task-level isolation. Denser event capture and stronger cross-modal verification would improve conditional reminder accuracy and long-term state tracking. As persistent work spans multiple users, shared devices, and longer deployments, explicit ownership and governance rules will also be needed. The runtime design and evaluation protocol offer a concrete basis for embodied agents that handle ongoing user responsibilities without constant restatement or step-by-step control.

\FloatBarrier
\bibliographystyle{unsrt}
\bibliography{references}

\clearpage

\end{document}